# Performance Analysis of Tesseract and EasyOCR for Bangla Optical Character Recognition on the Novel Bangla CrossHair Dataset

Abdulla Nasir Chowdhury
*Department of Electrical and Electronic Engineering*
*Leading University*
Sylhet, Bangladesh
abdullahnasirchowdhury1@gmail.com

Aftar Ahmad Sami
*Department of Computer Science and Engineering*
*Leading University*
Sylhet, Bangladesh
aftarahmadsami@gmail.com

Shah Masud Parvej Mamun
*Department of Electrical and Electronic Engineering*
*Leading University*
Sylhet, Bangladesh
smpmamun2000@gmail.com

Shakib Absar
*Department of Computer Science and Engineering*
*Leading University*
Sylhet, Bangladesh
sabsar42@gmail.com

Fuad Rahman
*Department of Software Engineering*
Taylor’s University
Kualalampur, Malaysia
fuadrahman185@gmail.com

* Md. Saidur Rahman Kohinoor
*Department of Information and Computer Science*
*King Fahd University of Petroleum and Minerals*
Dhahran, Saudi Arabia
g202391630@kfupm.edu.sa

***Abstract*— This paper presents a comparative study of key metrics for OCR engines in Bangla language processing. PyTesseract (a Python wrapper for Tesseract OCR) and EasyOCR were benchmarked on a novel dataset, “Bangla-CrossHair,” created for testing OCR engines. This dataset combines samples from “Bangla Text Detection and Recognition,” “Bangla Handwritten Characters,” and “Bangla Handwritten Words” datasets and includes diverse image types, such as blurred, clear, torn, and tilted. Results show EasyOCR outperforms PyTesseract in several scenarios, while PyTesseract consistently demonstrated faster processing. Since many OCR engines provide pre-trained capabilities, traditional metrics like training and validation accuracy are challenging to measure for some models, including PyTesseract. Instead, Character Level Accuracy, Word Level Accuracy, Levenshtein Distance, Character Error Rate, Word Error Rate, Precision, Recall, F1-Score, and Inference time were measured for an unbiased evaluation.**

## I. INTRODUCTION

OCR or Optical Character Recognition is the identification of textual data from a graphic. OCR Engines are algorithms developed to satisfy just that. Today OCR Engines have found usage in a multitude of machine learning applications. These include but are not limited to document digitization, data extraction (banking and finance, extraction of data from invoices, receipts, etc.), license plate recognition, content indexing (matching signatures, diagrams, etc.), translation and localization, text-to-speech applications, security and surveillance, medical records, document forgery detection, and many more [1].

A primitive approach in OCR Engines was to utilize template matching which is still applicable in modern day engines like the Tesseract OCR. However, this method when used raw has proven itself to be highly inefficient as can be observed in a study where detection is necessary from unconventional text images i.e., non-document graphics [4]. Today, the most popular OCR Engines are: Easy OCR,

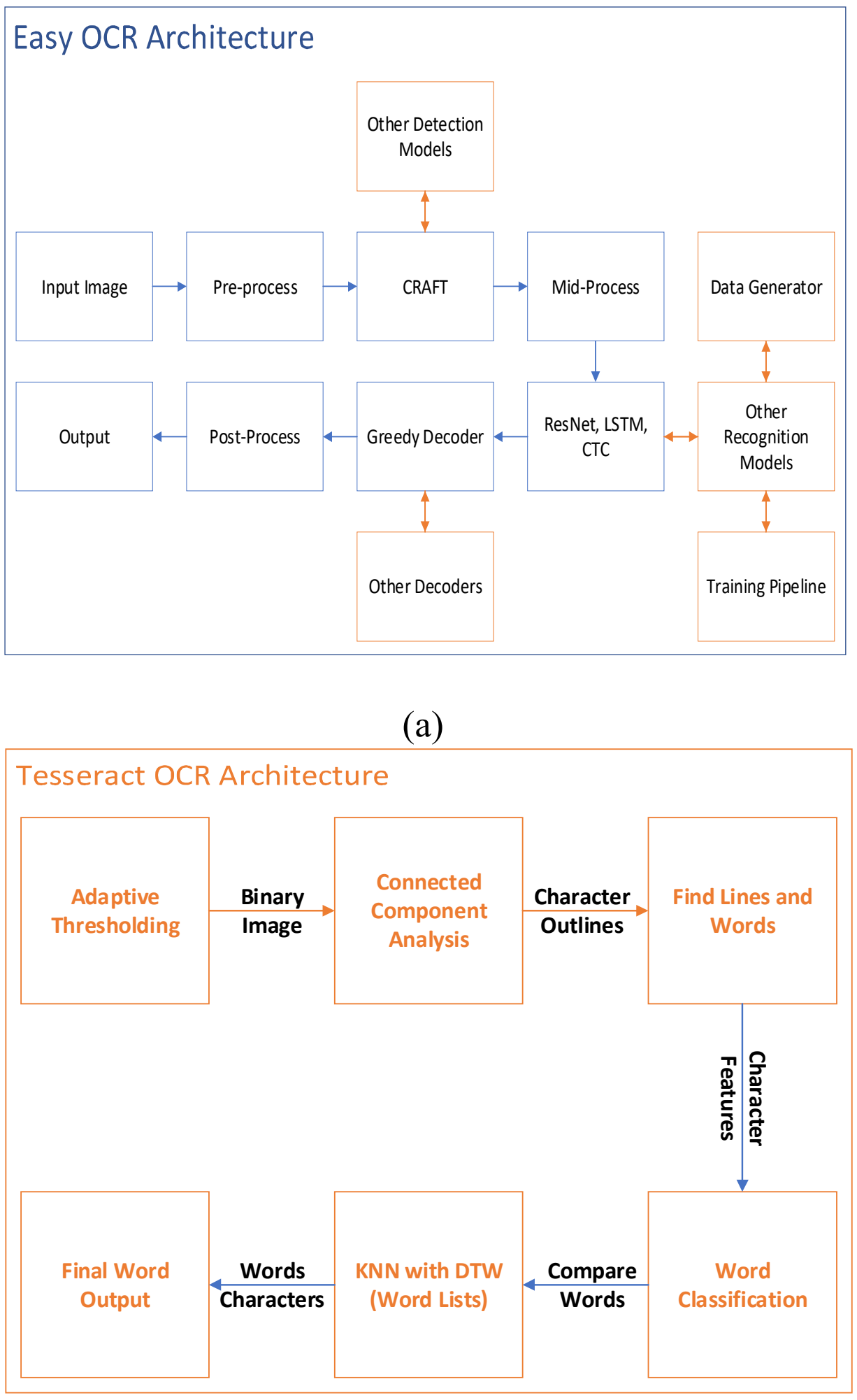

Fig. 1. Architectures of OCR Engines: (a) Easy OCR [2], (b) Tesseract OCR, KNN (K-Nearest Neighbors), DTW (Dynamic Time Warping) [3]

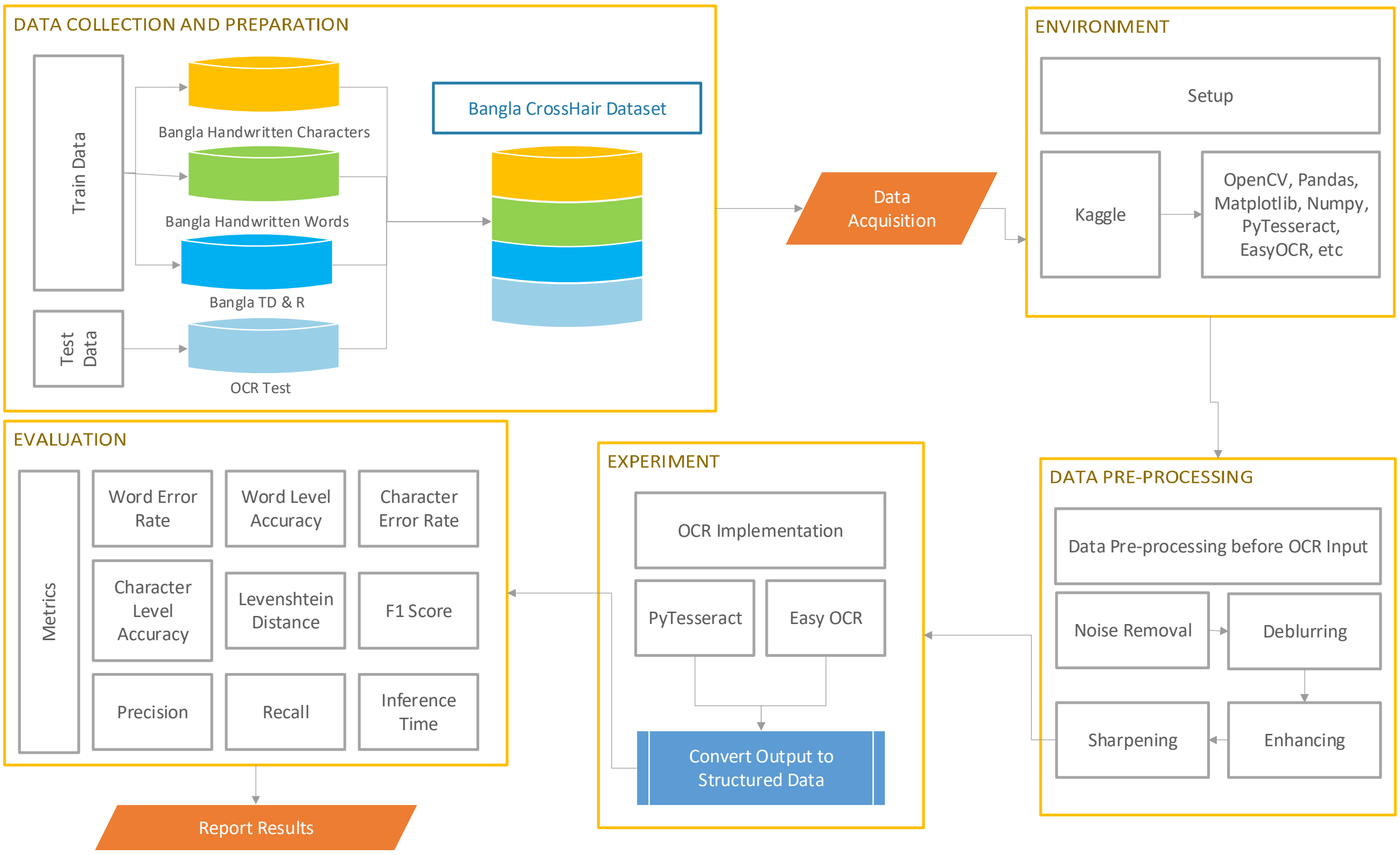

Fig. 2. Methodology Flowchart

Tesseract OCR and Paddle OCR. Easy OCR and Paddle OCR have become highly popular due to ease of use and precision.

The data, codes and implementations are available in our public notebooks and repository on **Kaggle** and **Github** respectively [19], [20]. In this research study we strived to impartially benchmark the OCR Engines: EasyOCR and PyTesseract on the Bangla-CrossHair dataset available in Kaggle. The subsequent sections of this paper are organized as follows: Section II provides a comprehensive literature review, Section III the implemented methodology for our analysis, Section IV presents the results and evaluation of the outcome and finally, Section V covers the discussion and conclusion followed by the references.

## II. LITERATURE REVIEW

Easy OCR makes use of popular deep learning algorithms for image classification, more appropriately convolutional neural networks like Residual Network and VGG paired with recurrent neural networks mainly LSTM (Long Short Term Memory) Networks and CTC (Connectionist Temporal Classification) as building blocks of it’s architecture. It also makes use of the Greedy Decoder Algorithm before post processing and CRAFT (Character Region Awareness For Text Recognition) after pre-processing. The CRAFT Algorithm is highly efficient as it produces character level bounding boxes making it easier for the RNNs and CNNs to detect the words and characters of interest. In place of CRAFT an FPN (Feature Pyramid Network) or an FCN (Fully Convolutional Network) might find it’s use to detect the text region. The logical conclusion is that the architecture of Easy OCR is fairly complex and heavily reliant on deep neural networks which contribute to slower performance in comparison to other OCR engines. However, Easy OCR provides highly accurate results when implemented for character recognition and performs well independent of whether it is on a document or not [5]. It is also comparatively easier to use. The problem with Easy OCR is probably the limited contextual understanding which is common to every OCR and it’s heavy dependence on image quality but these can be mitigated by training the engine on such challenging cases and pre-processing the input image respectively.

The architecture of Tesseract OCR is studied which, employs a much simpler architecture in contrast to Easy OCR [6]. In this OCR engine, only the LSTM RNN is utilized. This architecture relies heavily on traditional pre-processing and post-processing techniques such as Adaptive Thresholding, conversion of RGB to Binary, and Connected Component Analysis. Furthermore, KNN with DTW (Dynamic Time Warping) find their use case in post-processing. The simplicity of it’s architecture makes it perform poorly when tasked with analyzing the characters from any uneven surface and those that aren’t traditional documents. However, due to it’s simplicity and earlier access, it found significant application in Bangla Optical Character Recognition and it’s performance has been studied in several papers. It is especially popular in the detection of characters from license plates in Bangladesh [7] – [11]. The application of this algorithm is widespread and very satisfactory as can be seen from previous studies.

The comparison between their architectures is observed in Fig.1 (a) and (b). PyTesseract unlike Easy OCR allows users to fine-tune it easily so it can be used for fonts that are not available in the pre-trained version. This is a big plus for PyTesseract and one of the reasons behind its popularity in the computer vision community. Another pivotal reason behind it’s popularity is it’s simple architecture which consequently contributes to faster processing speeds. Due to the low graphics requirements of this OCR Engine, those getting started with this topic find PyTesseract more user-friendly. Another popular OCR engine is studied in [12], where the architecture of PP-OCR (Paddle-Paddle Optical Character Recognition) but more commonly called Paddle OCR is studied. It utilizes CNN, RNN and transformer based models which makes it highly capable in separating text from uneven surfaces as seen in [13]. In [14] the architecture of OCRopus is studied along with it’s performance on a characters dataset. OCRopus utilizes LSTM which is found similar to the architecture of Kraken OCR [15], which was developed for reading historical texts is also studied. The similarity stems from the fact that Kraken was developed as an improved fork of OCRopus. The improvement lies in the fact that, Kraken uses CNN in combination with LSTM. A study of Kraken’s performance on historic Arabic texts was provided in [16]. Due to the absence of Bangla language support in these OCR engines, they did not find any application in our study. Furthermore, a novel OCR Engine was developed et al. Abdulla integrating the linear SVM classifier into the last layer of a ResNet50 network after training it on his custom dataset [17], however their engine could have benefited from a comparative analysis against PyTesseract and EasyOCR which could have provided insight into the performance of his proposed model.

## III. METHODOLOGY

In order to ensure that the benchmarking of the engines is actually useful to the research community on Bangla OCR, it is crucial to be as transparent as possible. We followed several steps in order to make sure that this was not only unbiased but also up to acceptable standards. The steps have been visualized in Fig. 2. and explained in the following sections.

### *A. Data Preparation and Exploratory Data Analysis*

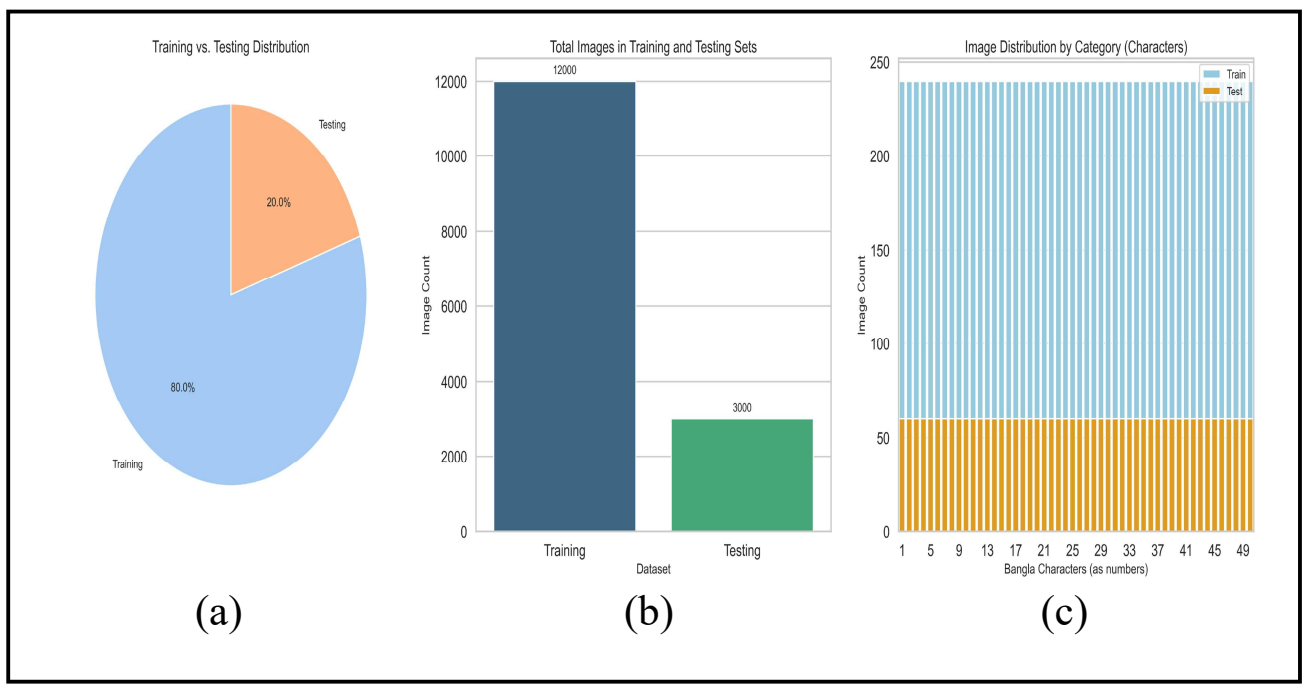

Fig. 3. Bangla characters folder data analysis: (a) 80:20 Split, (b) Total Images per category (c) Data Balance

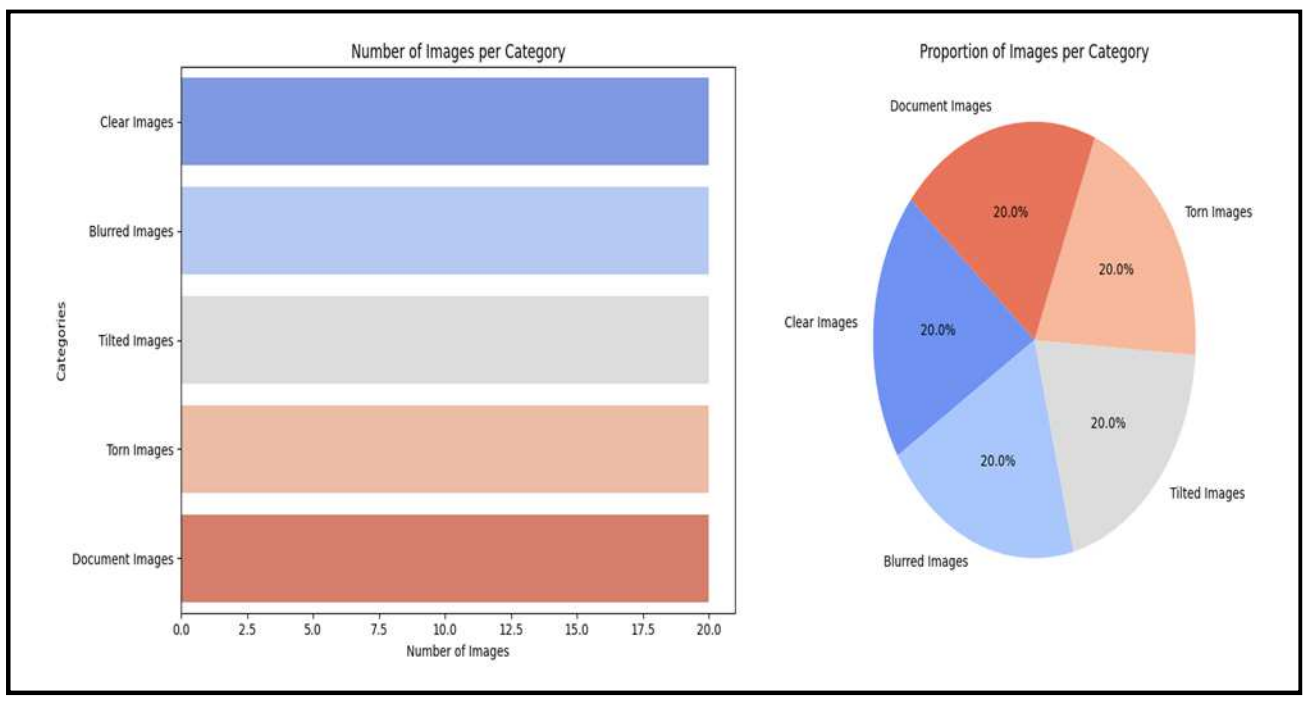

Fig. 4. OCR Engine test folder data analysis (20 images per category depicting a balanced dataset for testing).

Preparation of Bangla-CrossHair Dataset: Upon acquiring the Bangla Handwritten Characters dataset from Kaggle we split the images into train-test-split with 12,000 training images and 3000 testing images. We perform EDA (Exploratory Data Analysis) on the dataset as can be seen in Fig. 3. Fig.4. delineates the status of the OCR Test folder while performing the tests with 20 images per category: blurred, clear, document, torn and tilted images. The bangla words folder contains a set of words in bangla to train the data on. The histogram of the distribution of image heights and widths is depicted in Fig. 5. It is derived from this information that the distribution is gaussian.

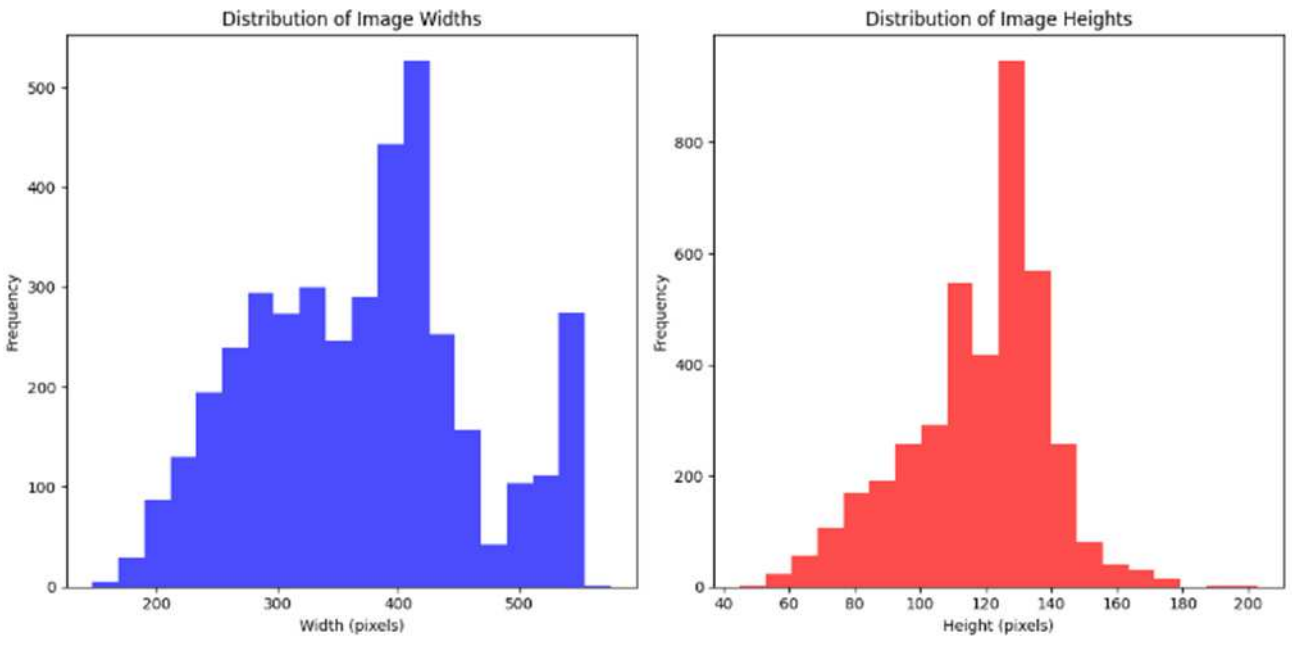

Fig. 5. Bangla words folder data analysis

At the time of this study, this novel dataset stands at around 300 MB allowing it to be easily usable. It is available on Kaggle under the name “Bangla-CrossHair,” so that it can serve as the common publicly available dataset for benchmarking OCR models. Further data will continue to be added to improve the robustness of the dataset. A sample of the dataset has been provided in Fig. 6.

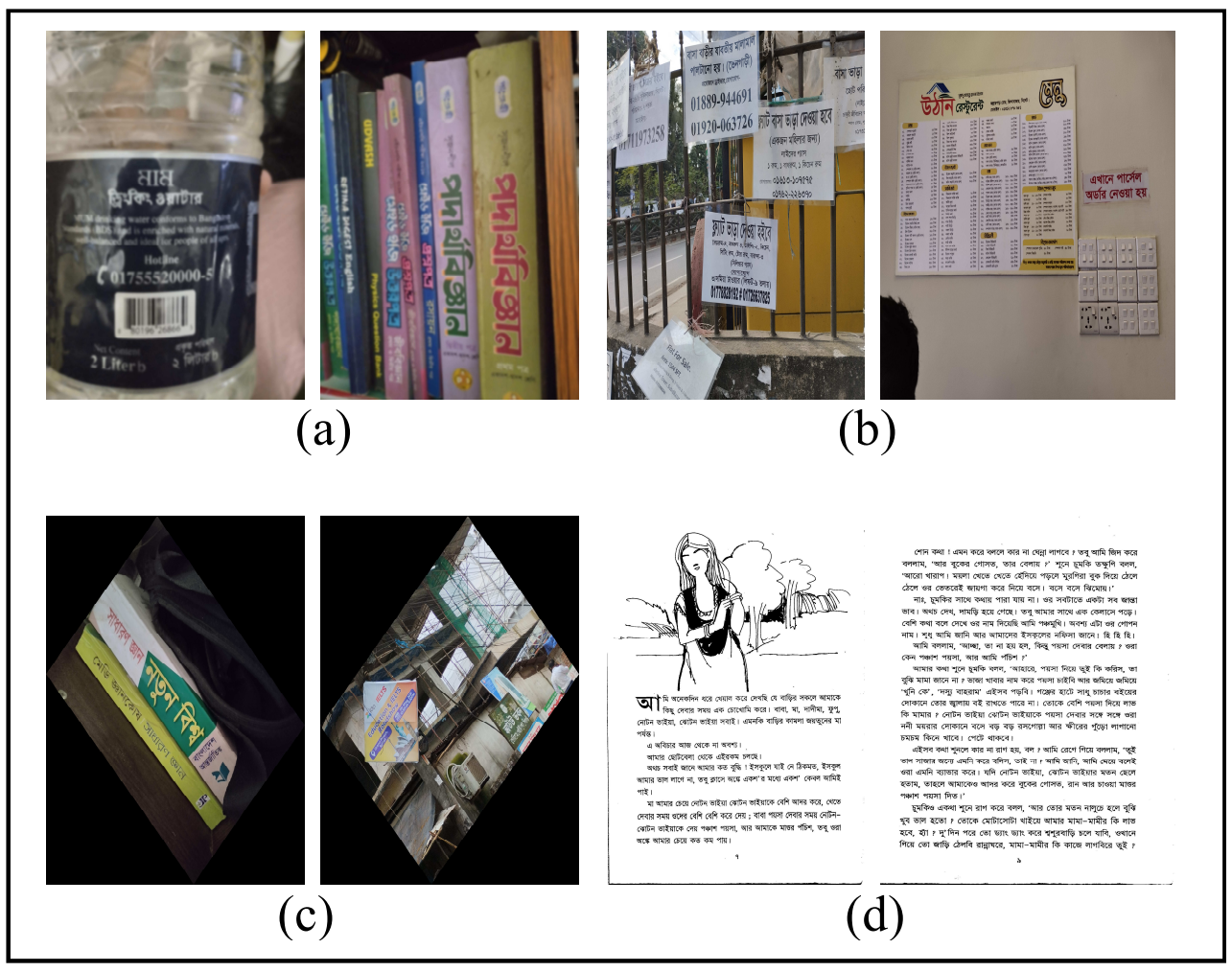

আমি অনেকদিন ধরে খেয়াল করে দেখছি যে বাড়ির সকলে আমাকে কিছু দেবার সময় এক চোখোমি করে। বাবা, মা, দাদীমা, ফুপু, নোটন ভাইয়া, ঝোটন ভাইয়া সবাই। এমনকি বাড়ির কামলা জয়তুনের মা পর্যন্ত।

এ অবিচার আজ থেকে না অবশ্য।

আমার ছোটবেলা থেকে এইরকম চলছে।

অথচ সবাই জানে আমার কত বুদ্ধি ! ইসকুলে যাই নে ঠিকমত, ইসকুল আমার ভাল লাগে না, তবু ক্লাসে অঙ্কে একশ'র মধ্যে একশ' কেবল আমিই পাই।

মা আমার চেয়ে নোটন ভাইয়া ঝোটন ভাইয়াকে বেশি আদর করে, খেতে দেবার সময় ওদের বেশি বেশি করে দেয় ; বাবা পয়সা দেবার সময় নোটন-ঝোটন ভাইয়াকে দেয় পঞ্চাশ পয়সা, আর আমাকে মাত্তর পঁচিশ, তবু ওরা অঙ্কে আমার চেয়ে কত কম পায়।

৭

শোন কথা ! এমন করে বললে কার না ঘেন্না লাগবে ? তবু আমি জিদ করে বললাম, 'আর বুকের গোসত, তার বেলায় ?' শুনে চুমকি তক্ষুণি বলল, 'আরো খারাপ। ময়লা খেতে খেতে হেঁদিয়ে পড়লে মুরগিরা বুক দিয়ে ঠেলে ঠেলে ওর ভেতরেই জায়গা করে নিয়ে বসে। বসে বসে ঝিমোয়।'

নাঃ, চুমকির সাথে কথায় পারা যায় না। ওর সবটাতে একটা সব জান্তা ভাব। অথচ দেখ, দামড়ি হয়ে গেছে। তবু আমার সাথে এক কেলাসে পড়ে। বেশি কথা বলে দেখে ওর নাম দিয়েছি আমি পঞ্চমুখি। অবশ্য এটা ওর গোপন নাম। শুধু আমি জানি আর আমাদের ইসকুলের নফিসা জানে। হি হি হি।

আমি বললাম, 'আচ্ছা, তা না হয় হল, কিন্তু পয়সা দেবার বেলায় ? ওরা কেন পঞ্চাশ পয়সা, আর আমি পঁচিশ ?'

আমার কথা শুনে চুমকি বলল, 'আহারে, পয়সা নিয়ে তুই কি করিস, তা বুঝি মামা জানে না ? ভাজা খাবার নাম করে পয়সা চাইবি আর জমিয়ে জমিয়ে 'খুনি কে', 'দস্যু বাহরাম' এইসব পড়বি। গঞ্জের হাটে সাধু চাচার বইয়ের দোকানে তোর জ্বালায় বই রাখতে পারে না। তোকে বেশি পয়সা দিয়ে লাভ কি মামার ? নোটন ভাইয়া ঝোটন ভাইয়াকে পয়সা দেবার সঙ্গে সঙ্গে ওরা ননী ময়রার দোকানে বসে বড় বড় রসগোল্লা আর ক্ষীরের গুঁড়ো লাগানো চমচম কিনে খাবে। পেটে থাকবে।

এইসব কথা শুনলে কার না রাগ হয়, বল ? আমি রেগে গিয়ে বললাম, 'তুই ভাল সাজার জন্যে এমনি করে বলিস, তাই না ? আমি জানি, আমি মেয়ে বলেই ওরা এমনি ব্যাভার করে। যদি নোটন ভাইয়া, ঝোটন ভাইয়ার মতন ছেলে হতাম, তাহলে আমাকেও আদর করে বুকের গোসত, রান আর চাওয়া মাত্তর পঞ্চাশ পয়সা দিত।'

চুমকিও একথা শুনে রাগ করে বলল, 'আর তোর মতন নালুচে হলে বুঝি খুব ভাল হতো ? তোকে মোটাসোটা খাইয়ে আমার মামা-মামীর কি লাভ হবে, হ্যাঁ ? দু'দিন পরে তো ড্যাং ড্যাং করে শ্বশুরবাড়ি চলে যাবি, ওখানে গিয়ে তো জাড়ি ঠেলবি রান্নাঘরে, মামা-মামীর কি কাজে লাগবিরে তুই ?

৯

Fig. 6. Sample Images of Bangla-CrossHair Dataset; (a) Blurred Images (b) Crisp Images (c) Tilted Images (d) Document Images

### *B. Setup*

Installation of required libraries on Kaggle was done followed by preprocessing of the images (deblurring, sharpening, etc.) using OpenCV for the OCR Engine input. All experiments were performed on Kaggle. No GPU was used in order to measure time required impartially and because training the engines is beyond the scope of this paper.

### *C. Studied Metrics*

The following metrics were studied:

*1) Word Level Accuracy and Word Error Rate:*

WLA (Word Level Accuracy) metric is calculated through a comparison of the words recognized by the OCR Engine with the ground truth words by calculating the percentage of correctly recognized words among all the words in the ground truth text. The formula for WLA:

$$\text{WLA} = \frac{\text{CRW}}{N_w} \tag{1}$$

Where;

CRW = number of correctly recognized words,
$N_w$ = total number of words in ground truth text

Another method of calculating WLA is by subtracting the value of WER from 1. The equation is as follows:

$$\text{WLA} = 1 - \text{WER} \tag{2}$$

Where;

WER = Word Error Rate[18]

The WER metric is used to measure the percentage of words that are incorrectly recognized or translated by the OCR Engine compared to a reference (ground truth) text. To calculate the word error rate for our case, word level-edit operations i.e., the summation of insertions, deletions and substitutions are mandatory. To calculate WER, the word level edit operations required to convert the engine detected text into ground truth text is normalized by the total number of words in the ground truth text.

$$\text{WER} = \frac{S + D + I}{N_w} * 100 \tag{3}$$

Where:

S = number of word substitutions (words in the recognized text that are different from the ground truth text).
D = number of word deletions (words missing in the recognized text but present in the ground truth text).
I = number of word insertions (extra words present in the recognized text but not in the ground truth text).

The number (S+D+I) represents the total number of word level errors. WER can then be expressed as a percentage. Note that,

$$\text{WER} + \text{WLA} = 1 \tag{4}$$

### 2) *Character Level Accuracy and Character Error Rate:*

CLA is measured by the percentage of characters that are correctly recognized by the engine compared to our reference (ground truth) text.

$$\text{CLA} = \frac{\text{CRC}}{N_c} \tag{5}$$

Where:

CRC = number of correctly recognized characters
$N_c$ = total number of characters in ground truth text

Similar to WLA, CLA provides an indication of the accuracy of our OCR Engine’s character recognition capabilities, taking into account insertion, deletion and substitution errors. Obviously higher character level accuracy denotes fewer discrepancies between system output and reference text i.e., better performance.

In the same manner as WLA, CLA can also be calculated by the following formula:

$$\text{CLA} = 1 - \text{CER} \tag{6}$$

Where;

CER = Character Error Rate [18]

The purpose of CER metric is to measure the proportion of characters that are incorrectly recognized by the OCR Engine compared to the ground truth text and is given by the formula:

$$\text{CER} = \frac{E}{N_c} * 100 \tag{7}$$

Where;

E = (S + D + I), is total number of errors, which is the sum of insertions, deletions and substitutions.

As we know,

$$\text{CER} + \text{CLA} = 1$$

$$\Rightarrow \quad \text{CER} = 1 - \text{CLA} \tag{8}$$

Where;

CLA = Character Level Accuracy [18]

### 3) *Levenstein Distance (Edit Distance):*

It is also known as the edit distance and is a measure of the similarity between two strings. it is given by the formula:

$$\text{lev}(a, b) = \begin{cases} |a| & ; \text{ if } |b| = 0 \\ |b| & ; \text{ if } |a| = 0 \\ \text{lev}(\text{tail}(a), \text{tail}(b)) & ; \text{ if head}(a) = \text{head}(b) \\ 1 + \min \begin{cases} \text{lev}(\text{tail}(a), b) \\ \text{lev}(a, \text{tail}(b)) \\ \text{lev}(\text{tail}(a), \text{tail}(b)) \end{cases} & \text{otherwise} \end{cases} \tag{9}$$

The edit distance between two strings s and t is calculated using dynamic programming and is defined by the above recursive formula. The higher the Levenstein distance the worse performance of the OCR Engine, as the minimum number of edits required to convert s into t is measured by the edit distance [18]. In our case, s will be the OCR Engine output and t will be the ground truth text.

### 4) *Precision, Recall, F1-score:*

The ability to avoid false positives by a system is determined by it’s precision. Generally, higher precision means better performance. The formula is given by:

$$\text{Precision} = \frac{TP}{TP + FP} \tag{10}$$

Where;

TP = True Positives
FP = False Positives [18]

Recall, also known as sensitivity or true positive rate, is used to measure the proportion of correctly predicted positive instances among all actual positive instances in the dataset. The formula is given by:

$$\text{Recall} = \frac{TP}{TP + FN} \tag{11}$$

Where:

FN = False Negatives [18]

The F1 score is the harmonic mean of precision and recall. To trade-off between precision and recall, F1 score is used. [24] The formula used to measure the F1 score is:

$$\text{F1 Score} = 2 * \frac{\text{Precision} * \text{Recall}}{\text{Precision} + \text{Recall}} \tag{12}$$

# IV. RESULTS

Here, output comparison, metric evaluation and inference time are studied on the same sample at different instances.

## *A. Output Comparison*

TABLE I. OUTPUT VISUALIZATION

| Type | Image | PyTesseract | EasyOCR |
| --- | --- | --- | --- |
| Blurred | 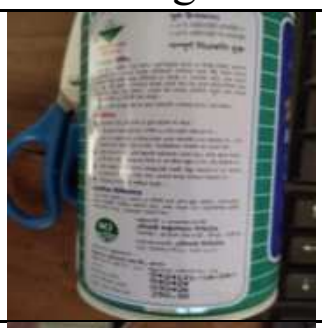 | 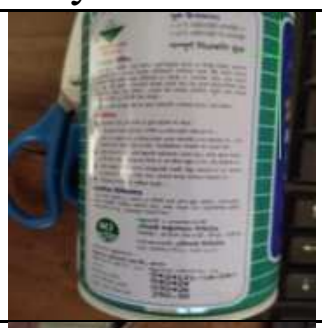 | 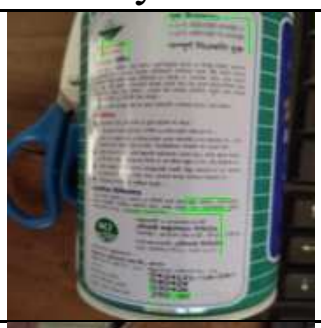 |
| Crisp | 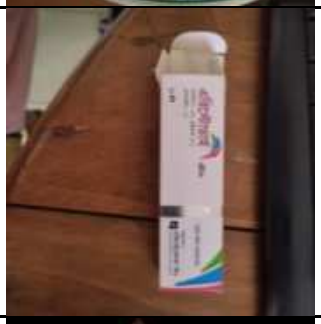 | 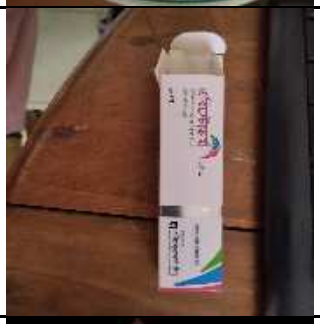 | 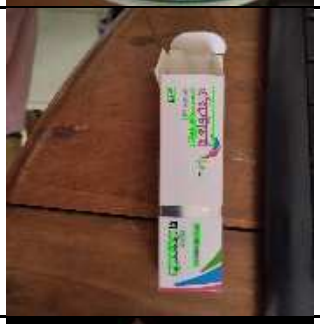 |
| Tilted | 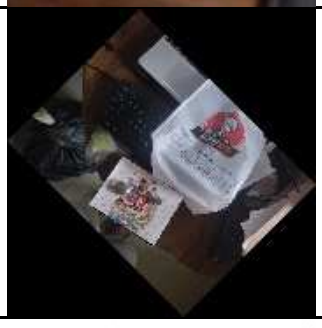 | 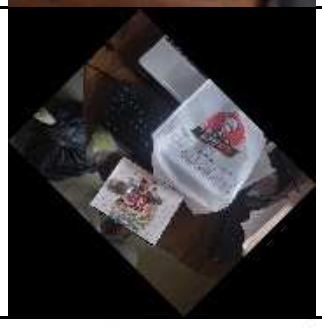 | 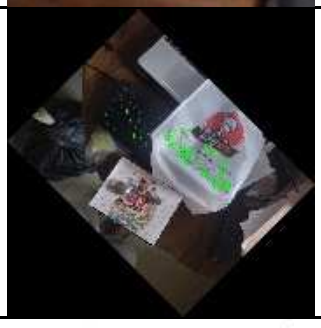 |
| Doc | 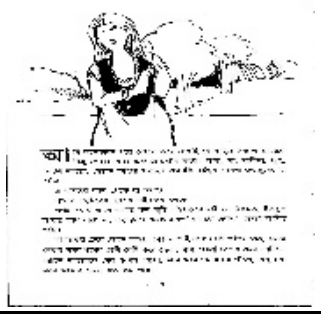 | 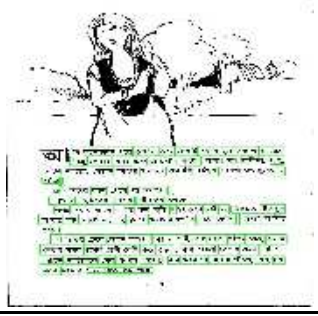 | 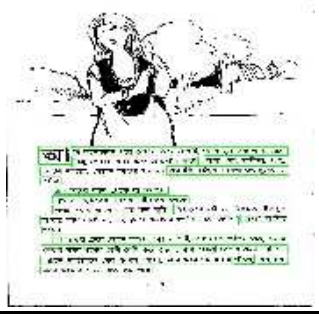 |

Table I illustrates that PyTesseract could neither detect nor classify text from challenging instances of images that are not regular documents while EasyOCR seamlessly detected the text locations with misclassifications. Improvement in EasyOCR’s performance is possible if it is trained on such challenging instances which is beyond the scope of this paper.

## *B. Metrics Evaluation*

TABLE II. PYTESSERACT METRIC EVALUATION

| PyTesseract | | | | | |
| --- | --- | --- | --- | --- | --- |
| Image Instances | WER | WLA | CER | CLA | LD |
| 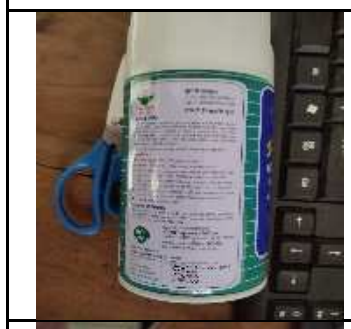 | 100% | 0% | 100% | 0% | 182 |
| 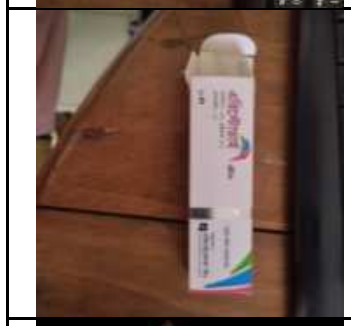 | 79.20% | 20.80% | 61.90% | 38.10% | 1035 |
| 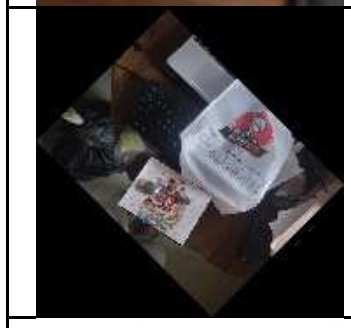 | 100% | 0% | 100% | 0% | 580 |
| 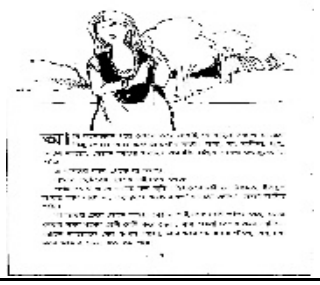 | **55.60%** | **44.40%** | **51.16%** | **48.84%** | **596** |

For the metrics, WER, WLA, CER, CLA and LD of the OCR Engines are studied on a sample of the whole dataset to display on this paper in Tables II for PyTesseract and III for Easy OCR. Bold indicates better performance than it’s counterpart. PyTesseract scores better only in LD for documents as can be seen from Table III and Table IV.

TABLE III. EASYOCR METRIC EVALUATION

| EasyOCR | | | | | |
| --- | --- | --- | --- | --- | --- |
| Image Instances | WER | WLA | CER | CLA | LD |
| 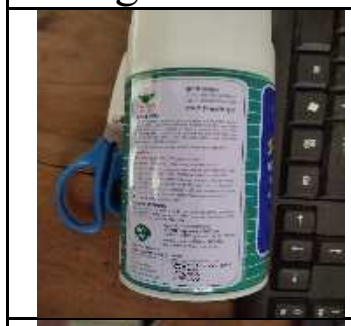 | **100%** | **0%** | **98.35%** | **1.65%** | **179** |
| 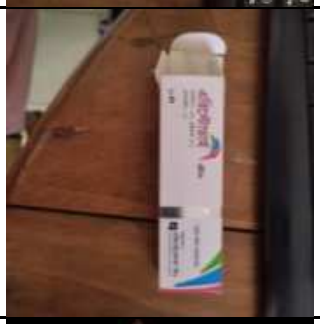 | **60.58%** | **39.42%** | **39.17%** | **60.83%** | **655** |
| 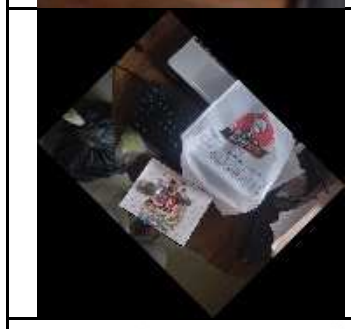 | **97.89%** | **2.11%** | **80.86%** | **9.14%** | **469** |
| 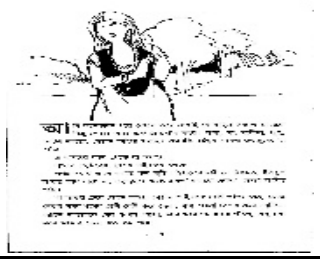 | 61.44% | 38.56% | 53.39% | 46.61% | 622 |

All the metrics including precision, recall and F1 score have been measured on the entire dataset and the average performance of each has been shared here and can be seen in Table IV. Bold indicates better performance than it’s counterpart in Table IV.

TABLE IV. SUMMARY OF OCR TEST (AVERAGE)

| EASY OCR | | | | | | | | |
| --- | --- | --- | --- | --- | --- | --- | --- | --- |
| Sl.no | WER | WLA | CER | CLA | LD | P | R | F1 |
| 1 | 29.5 | 70.5 | 13.1 | 86.8 | 187.7 | 91.4 | 93.8 | 92.6 |
| 2 | **93.3** | **6.7** | **74.7** | **25.3** | 489.3 | **53.3** | **45.2** | **45.9** |
| 3 | **99.6** | **0.4** | **95.8** | **4.2** | **679.4** | **40.4** | **10.7** | **15.6** |
| 4 | **98.6** | **1.4** | **81.4** | **19.6** | **548.3** | **52.9** | **43.6** | **45.6** |
| 5 | **94.8** | **5.2** | **75.5** | **24.5** | **451.2** | **49.7** | **44.4** | **44.6** |
| PyTesseract | | | | | | | | |
| 1 | **14.05** | **85.95** | **6.32** | **93.8** | **81.6** | **93.1** | **96.8** | **94.9** |
| 2 | 94.37 | 5.63 | 88.6 | 11.4 | **488.1** | 36.8 | 25.2 | 26.4 |
| 3 | 100 | 0 | 99.4 | 0.6 | 688.2 | 13.0 | 3.12 | 4.68 |
| 4 | 100 | 0 | 100 | 0 | 692.8 | 0 | 0 | 693 |
| 5 | 100 | 0 | 88.95 | 11.0 | 464.1 | 34.7 | 29.7 | 29.4 |

Here, 1, 2, 3, 4, 5 stands for document images, clear images, blurred images, tilted images and torn images respectively.

## *C. Inference Time Comparison*

Figures 7(a) and 7(b) depicts the inference time of the engines for 20 images over 5 categories. The average inference time over a 100 data points is presented in Table V.

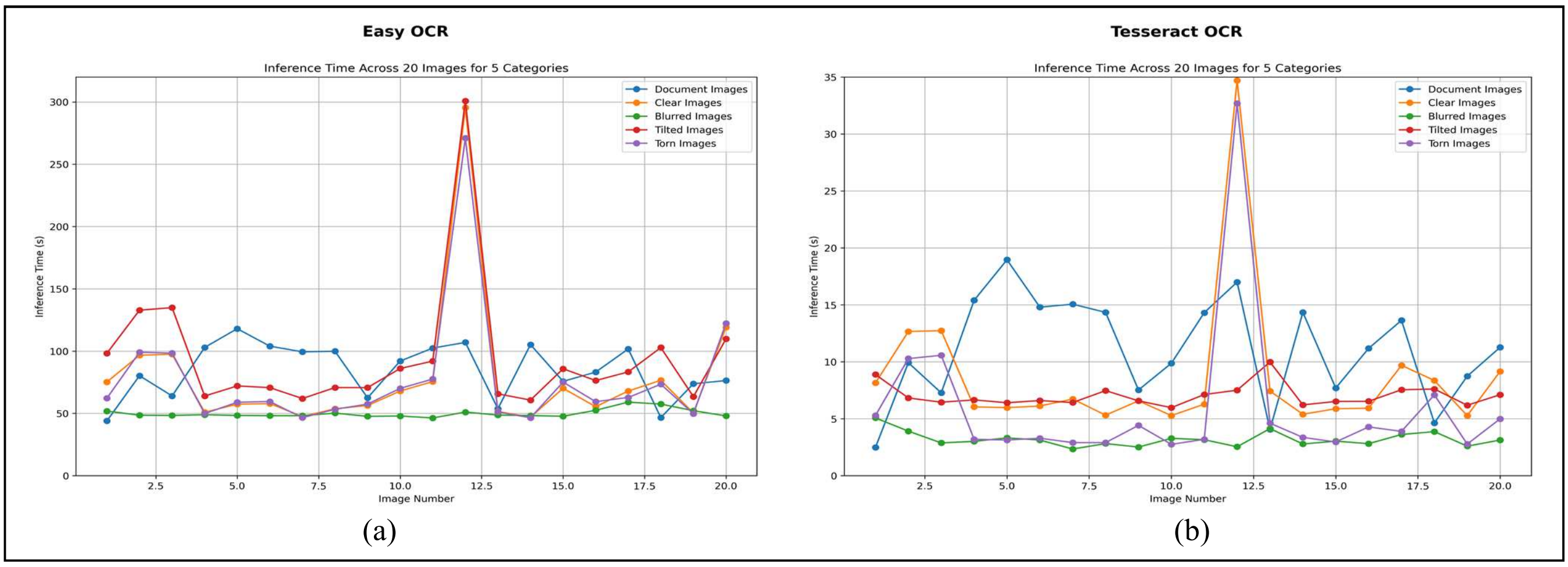

Fig. 7. Inference Time Comparison: (a) Easy OCR Inference Time (b) Tesseract OCR Inference Time

TABLE V. AVERAGE INFERENCE TIME COMPARISON

| Instance | Easy OCR | PyTesseract |
|---|---|---|
| Document Images | 88.53 (s) | **11.21 (s)** |
| Crisp Images | 80.82 (s) | **8.68 (s)** |
| Blurred Images | 52.31 (s) | **3.19 (s)** |
| Tilted Images | 98.52 (s) | **7.03 (s)** |
| Torn Images | 79.57 (s) | **5.93 (s)** |

## V. DISCUSSION AND CONCLUSION

We put an end to the long debate on which OCR Engine is better for Bangla OCR between PyTesseract and Easy OCR. The tests performed here can be reproduced easily as the dataset is available on Kaggle. It can be strongly concluded that while PyTesseract struggles to detect characters in challenging instances, EasyOCR can detects the text with the competitive accuracy. The success of EasyOCR can be contributed to it’s deep learning architecture. PyTesseract is almost 10 times faster than EasyOCR as can be seen from the inference time analysis. This study also proves PyTesseract to be better than EasyOCR at extracting text from documents.